\ifdefined\pdfminorversion\pdfminorversion=7\relax\fi
\documentclass[sigconf,nonacm]{acmart}
\usepackage{stfloats}
\setcopyright{none}
\acmDOI{}
\acmISBN{}
\makeatletter
\@ifundefined{hyxmp@parse@acmart}{}{\let\hyxmp@parse@acmart\relax}
\@ifundefined{KV@Hyp@keeppdfinfo}{}{\hypersetup{keeppdfinfo}}
\makeatother

\begin{document}
\title[PowerStateBench]{PowerStateBench: Benchmarking State Inference under Limited Observations in Power Systems}
\author{Junquan Gu}
\affiliation{%
  \institution{Shanghai University of Electric Power}
  \city{Shanghai}
  \country{China}}
\email{gujunquan@shiep.edu.cn}
\makeatletter
\AddToHookNext{cmd/@mkauthors/after}{\global\dp\mktitle@bx=\dimexpr\dp\mktitle@bx+12pt\relax}
\makeatother

\begin{abstract}
Data-driven state inference is essential for the safe operation, intelligent maintenance, and efficient energy management of modern power systems.
In physical systems, however, limited measurements often leave the true state undetermined because similar observations can arise from markedly different operating conditions.
Existing power system datasets focus primarily on prediction under fixed observation conditions, making it difficult to assess state ambiguity and the value of additional measurements systematically.
We introduce PowerStateBench, a comprehensive resource for power system state inference that comprises a benchmark dataset, a data generation tool, and a Python library.
PowerStateBench introduces a bidirectional controlled construction paradigm that decouples latent states from available observations, treating them as two separately controllable dimensions for diagnosing state ambiguity and evaluating the value of observations under physical constraints.
In a systematic evaluation of twenty baselines across three scenarios and six tasks, the household-averaged error rate of a strong baseline for non-intrusive load monitoring rises from about 23\% on ordinary dishwasher events to 62\% on difficult events with concurrent load changes, while a second measurement station improves fault localization accuracy by 15 to 26 percentage points across five simulated distribution feeders.
\end{abstract}

\maketitle
\hypersetup{pdfauthor={Junquan Gu},pdfsubject={Author preprint},pdfcreator={LaTeX}}

\setcounter{dbltopnumber}{1}
\newcommand{\resultfigure}[5]{%
\begin{figure*}[#5]
\centering
\includegraphics[width=\textwidth]{results/#1.pdf}
\caption{#3}\label{fig:#2}
\Description{#4}
\end{figure*}}
\section{Introduction}
Power systems supply the electricity on which modern societies depend. As distributed generation and smart appliances become more widespread, operators increasingly rely on electrical measurements to infer system states, schedule maintenance, and manage energy use. The International Energy Agency estimates that annual investment in electricity grids worldwide has reached approximately US\$400 billion~\cite{iea2026}. Making effective use of that infrastructure depends in part on what its meters can reveal. Two households with rooftop photovoltaic systems, for example, can report nearly identical net demand even when one consumes far more electricity than the other. Higher solar generation can mask the difference. Reliable inference requires identifying which states are difficult to distinguish from the available measurements and determining which additional observations can resolve those ambiguities.

Machine learning has been applied to load monitoring~\cite{hart}, power flow prediction, and fault diagnosis~\cite{faultgcn}. PowerGraph provides benchmarks for power flow, optimal power flow, and cascading failures~\cite{powergraph}. PF$\Delta$ benchmarks power flow solvers under changes in load, generation, and network topology~\cite{pfdelta}. These resources allow researchers to study how prediction accuracy varies across operating conditions. Diagnosing ambiguity under limited observations requires two further comparisons. First, the underlying state and the recorded signals typically vary together. Without examples that differ in state but closely match in their observable signals, aggregate prediction errors reveal little about which states a model confuses. Second, datasets rarely provide multiple observation sets for the same event under a common evaluation protocol. When both the events and the available measurements change, differences in performance cannot isolate the marginal value of an additional measurement.

\begin{figure}[!t]
\centering
\includegraphics[width=\columnwidth]{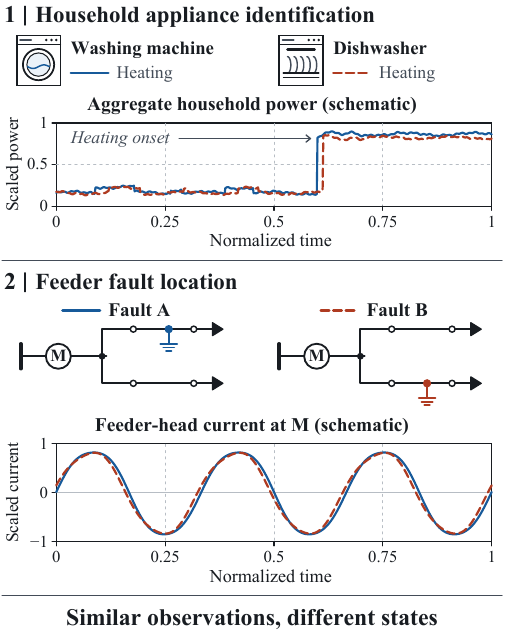}
\caption{Similar observations can conceal different states. A washing machine and a dishwasher can produce similar power changes during heating. Faults on different branches can yield similar currents at the feeder head.}
\label{fig:motivation}
\Description{Schematic curves compare household power during washing machine and dishwasher heating, and feeder-head currents for two distinct ground-fault locations.}
\end{figure}

We propose a bidirectional controlled construction paradigm that decouples the state of interest from the information available to the model. In one direction, we construct or match physically plausible examples with similar observations and different underlying states. For instance, similar changes in household power can arise from different appliances (Figure~\ref{fig:motivation}). In the other direction, we hold the underlying event fixed and vary the measurements available for inference. A fault on a distribution feeder can be assessed from the feeder head alone or from two stations observing the same event. Together, these comparisons connect the states that a model struggles to distinguish with the measurements that can resolve the ambiguity.

We implement this paradigm in PowerStateBench, a resource that combines real measurements with physically constrained simulations. The three scenarios are Electrical Safety, Household Energy, and Distribution Networks. The benchmark dataset defines six related tasks with standardized protocols for inferring states and measuring the value of additional observations. The data generation tool enables controlled variation of physical parameters and observation conditions. The Python library provides a common interface for running experiments and extending the evaluation to new models.

We evaluate twenty baselines drawn from classical machine learning, tabular deep learning, time series modeling, and graph neural networks. We further study the value of individual measurements, generalization across settings, and whether predictions for one task improve decisions in another. In non-intrusive load monitoring, a residual network misclassifies 22.8\% of ordinary dishwasher events and 62.0\% of those with concurrent changes in other loads, averaged equally across six households. The comparison uses 194 matched pairs. In fault localization, adding a second station improves accuracy by 15 to 26 percentage points across five simulated feeders when both stations measure voltage and current.

The main contributions of this work are as follows. First, we formulate a joint evaluation of state ambiguity and the marginal value of additional observations in power systems. Second, we implement bidirectional control of states and observations in a benchmark dataset, a data generation tool, and a Python library spanning three scenarios and six tasks. Third, we quantify how ambiguity affects strong baselines, measure the gains from additional observations, and examine generalization across settings and information transfer between tasks.

\section{Related Work}
\label{sec:related}

\noindent\textbf{Power-System Datasets and State Inference.}
Existing electrical datasets support data-driven inference at household and network scales. UK-DALE, REFIT, IDEAL, DEDDIAG, and AMPds2 provide household measurements and appliance-level or contextual observations~\cite{ukdale,refit,ideal,deddiag,ampds}, while Ausgrid records residential electricity consumption and photovoltaic generation~\cite{ausgrid}. At the network level, PGLib-OPF and PowerGraph establish evaluation resources for power flow, optimization, and cascading failures~\cite{pglibopf,powergraph}. These resources underpin appliance-level inference~\cite{seq2point,nilmtk}, behind-the-meter photovoltaic disaggregation~\cite{pvgtd,pvpaper}, and distribution grid topology learning~\cite{topologytutorial}. PowerStateBench extends this landscape by organizing electrical states and observations into controlled evaluation instances that expose the limits of inference under varying observation conditions.

\noindent\textbf{State Ambiguity and Observation Value.}
Limited measurements can leave distinct physical states unresolved~\cite{obs,bayes}. Distribution state estimation addresses such uncertainty through learned relationships among measurements and physical constraints~\cite{learningdse,wlav,pgl}, while fault localization and meter placement studies investigate how additional measurements resolve competing fault hypotheses or improve observability~\cite{faultmeters,meterplacement,sensor}. Active feature acquisition methods~\cite{active} and benchmarks~\cite{afabench} quantify the predictive utility of additional inputs. PowerStateBench unifies state ambiguity and observation value across multiple electrical scenarios: it pairs distinct states with similar observations and varies available measurements while holding the state fixed. This bidirectional controlled construction enables systematic evaluation of both inference limitations and the measurable benefits of additional observations.

\begin{figure*}[!t]
\centering
\includegraphics[width=.72\textwidth]{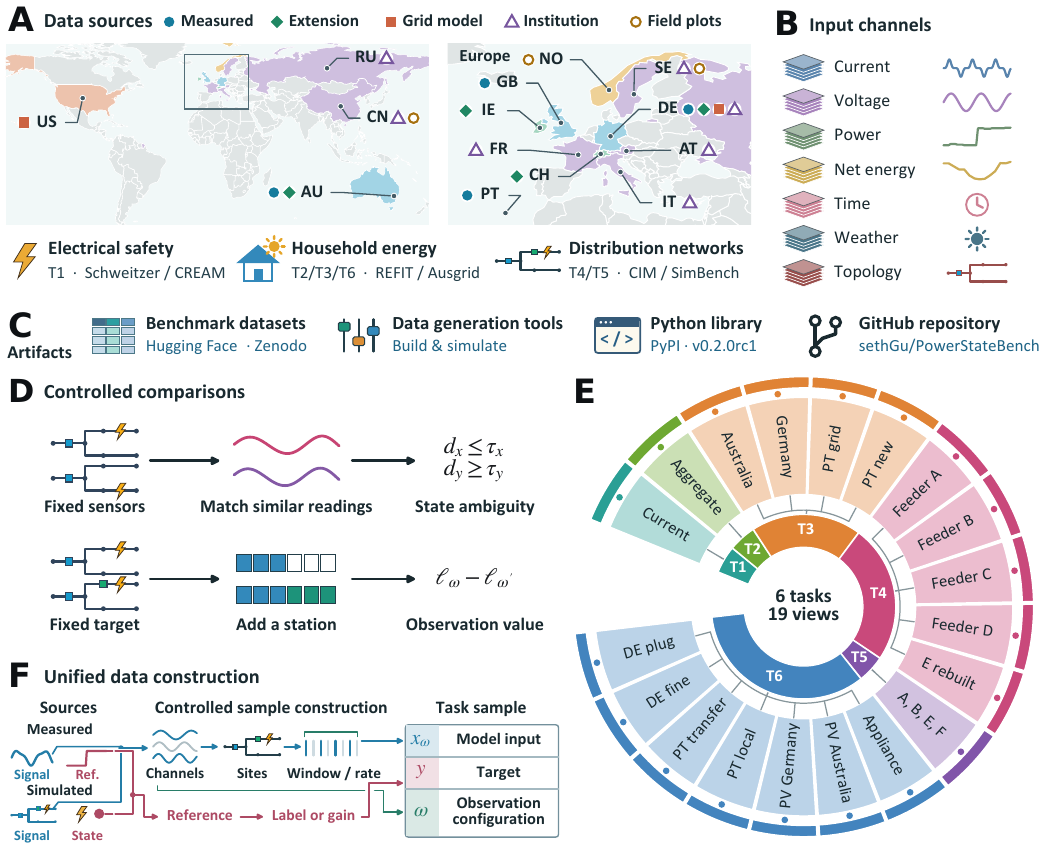}
\caption{PowerStateBench construction. Across three scenarios, we match similar readings from distinct states and vary observations of a fixed state. Six tasks and 19 views share a common format for inputs, targets and observation settings.}
\label{fig:framework}
\Description{The map distinguishes measurements, extended validation measurements, grid models, source institutions and field plots from published studies. Electrical safety, household energy and distribution networks supply six tasks with 19 observation views. PowerStateBench provides datasets, construction tools and a Python library. Controlled comparisons test state ambiguity and observation value. Each sample records the model input, target and observation configuration.}
\end{figure*}

\section{PowerStateBench Artifacts}
\label{sec:artifacts}

PowerStateBench is an open research resource for power system state inference under limited observations. It covers electrical safety, household energy, and distribution networks. We release three complementary components for these scenarios. The benchmark datasets standardize evaluation, the construction tools generate new evaluation instances, and the Python library supports reproducible experiments. All software is available on \href{https://github.com/sethGu/PowerStateBench}{\underline{GitHub}}\footnote{\url{https://github.com/sethGu/PowerStateBench}} (current release v0.2.0rc1).

\subsection{Benchmark Datasets}
PowerStateBench provides standardized datasets for six tasks across the three scenarios. They include electrical waveforms, household energy time series, distribution network topologies, and electrical measurements. We combine measurements from multiple regions with distribution network simulations of known physical states (Figure~\ref{fig:field}). Each dataset includes observation fields, ground truth or reference labels, and paired evaluation instances. Fixed splits and common metrics support model comparisons across observation conditions. \par\begingroup\raggedright\noindent We provide three versioned packages with checksums. The downloads are \mbox{\textit{Core}~\href{https://huggingface.co/datasets/gujunquan/powerstatebench-core}{\textcolor{blue!48!black}{[Hugging Face]}}~\href{https://doi.org/10.5281/zenodo.25714189}{\textcolor{blue!48!black}{[Zenodo DOI]}}}\footnote{\url{https://huggingface.co/datasets/gujunquan/powerstatebench-core}\newline \url{https://doi.org/10.5281/zenodo.25714189}}, \mbox{\textit{Australia}~\href{https://huggingface.co/datasets/gujunquan/powerstatebench-australia}{\textcolor{blue!48!black}{[Hugging Face]}}~\href{https://doi.org/10.5281/zenodo.25714219}{\textcolor{blue!48!black}{[Zenodo DOI]}}}\footnote{\url{https://huggingface.co/datasets/gujunquan/powerstatebench-australia}\newline \url{https://doi.org/10.5281/zenodo.25714219}}, and \mbox{\textit{Urban}~\href{https://huggingface.co/datasets/gujunquan/powerstatebench-urban}{\textcolor{blue!48!black}{[Hugging Face]}}~\href{https://doi.org/10.5281/zenodo.25714156}{\textcolor{blue!48!black}{[Zenodo DOI]}}}\footnote{\url{https://huggingface.co/datasets/gujunquan/powerstatebench-urban}\newline \url{https://doi.org/10.5281/zenodo.25714156}}. Section~\ref{sec:design} defines the tasks and explains the rationale for their construction.\par\endgroup

\subsection{Data Construction Tools}
Researchers can invoke the construction tools independently to extend the benchmark. The tools convert measured data, generate observation views, and run physics-based simulations of distribution networks. Where supported, researchers can configure observation conditions, measurement locations, and simulation parameters. The outputs include standardized observations, corresponding states, generation settings, and checksum files. They integrate directly with the common evaluation pipeline. Researchers can reproduce experiments on the public benchmark or create instances for new observation conditions. The tool code and documentation are available on \href{https://github.com/sethGu/PowerStateBench/blob/v0.2.0rc1/docs/BUILD.md}{\textcolor{blue!48!black}{\underline{GitHub}}}\footnote{\url{https://github.com/sethGu/PowerStateBench/blob/v0.2.0rc1/docs/BUILD.md}}.

\resultfigure{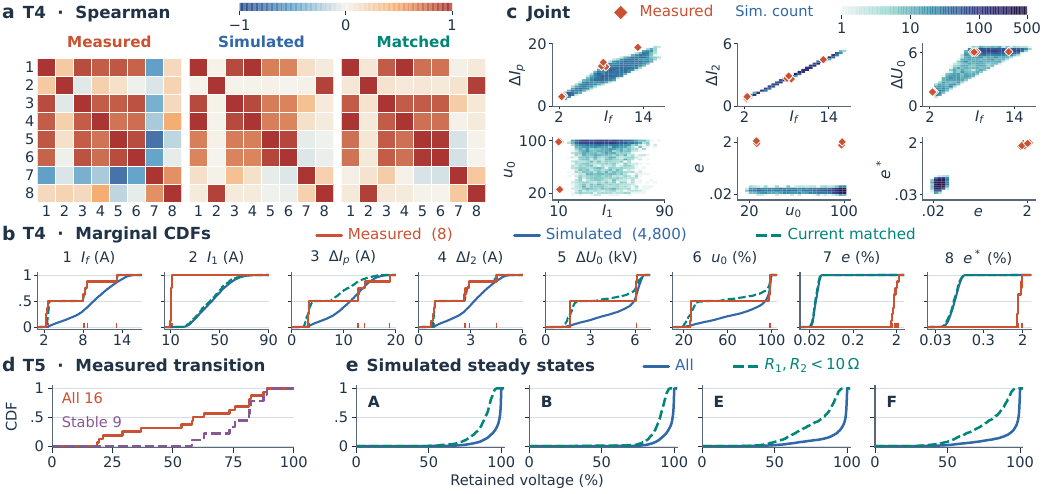}{field}{Measured and simulated ground faults. Current matching narrows the gap between T4 medians. Joint distributions still differ, and T5 voltage retention varies between field transitions and steady states simulated on four separate feeders.}{Three correlation matrices, eight cumulative distributions, six paired signal plots, and measured and simulated voltage retention curves for T4 and T5.}{!b}
\subsection{Python Library}
The standalone PowerStateBench Python library provides a common interface for data access and evaluation across all tasks. Researchers can install and verify the datasets, load specific observation views and data splits, and score model predictions without writing adapters for individual data sources. It also provides sample generators for supported tasks. A command-line interface, examples, and scripts help researchers reproduce model comparisons under identical conditions. We distribute the library under the MIT license via \href{https://pypi.org/project/powerstatebench/0.2.0rc1/}{\textcolor{blue!48!black}{\underline{PyPI}}}\footnote{\url{https://pypi.org/project/powerstatebench/0.2.0rc1/}} and the \href{https://github.com/sethGu/PowerStateBench/releases/tag/v0.2.0rc1}{\textcolor{blue!48!black}{\underline{GitHub Release}}}\footnote{\url{https://github.com/sethGu/PowerStateBench/releases/tag/v0.2.0rc1}}.

\noindent\texttt{pip install powerstatebench==0.2.0rc1}

\section{Benchmark Design}
\label{sec:design}

\subsection{Problem Definition}
Let $s$ denote the physical state of a power system, $y=h(s)$ the target of inference, and $x_\omega$ the information available under observation configuration $\omega$. PowerStateBench frames state inference under limited observations as two evaluation problems.

\noindent\textbf{State ambiguity.} Distinct target states can yield similar observations. For two instances $i$ and $j$ observed under the same configuration, we characterize ambiguity by
\begin{equation}
 d_x(x_\omega^{(i)},x_\omega^{(j)})\leq\tau_x,\qquad
 d_y(y_i,y_j)\geq\tau_y .
 \label{eq:ambiguity}
\end{equation}
Each task defines the distances and thresholds that determine how closely observations match and how far apart the targets must be to test whether a model can distinguish the states.

\noindent\textbf{Observation value.} For a fixed target state, we compare prediction losses under the initial configuration $\omega$ and an expanded configuration $\omega'$. The value of the additional information for instance $i$ is
\begin{equation}
 V_i=\ell(y_i,\hat y_{\omega,i})-\ell(y_i,\hat y_{\omega',i}).
 \label{eq:value}
\end{equation}
This evaluation paradigm applies to any power system inference problem that involves distinguishing states from limited observations or assessing the value of additional measurements.

\resultfigure{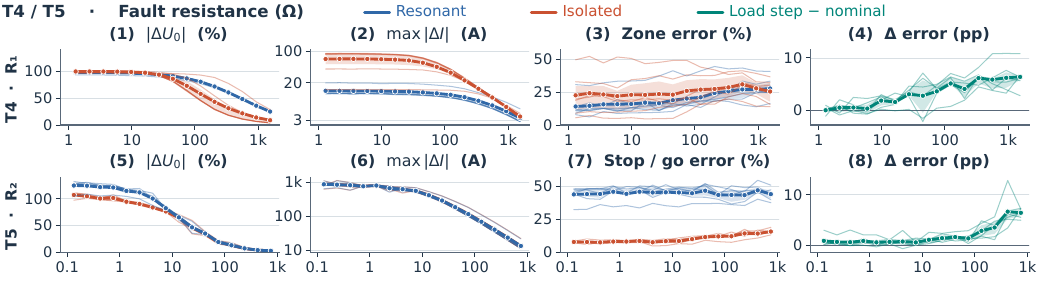}{sweeps}{Operating conditions on six simulated feeders. Voltage and current changes and inference errors vary with fault resistance and grounding. A load step changes inference errors while the fault locations and target labels remain fixed.}{Eight plots compare T4 zone and T5 inspection errors and electrical changes under two grounding modes and a load perturbation.}{!t}
\subsection{Bidirectional Controlled Construction}
We decouple physical states and observation configurations by treating them as two independent dimensions of construction (Figure~\ref{fig:framework}).

\noindent\textbf{Controlling the state.} We fix the observation configuration and construct or match instances with different target states but similar observations. These comparisons isolate physical differences that models struggle to identify.

\noindent\textbf{Controlling the observations.} We hold the target state fixed and vary the measured variables, sensor locations, time window, or sampling resolution. The resulting views quantify the contribution of additional observations to state inference.

Physical consistency, controlled comparisons, and reproducibility guide both directions. We construct representative instances from real measurements and simulations subject to electrical constraints. Common observation conditions, reference states, and evaluation protocols support fair comparisons.

\resultfigure{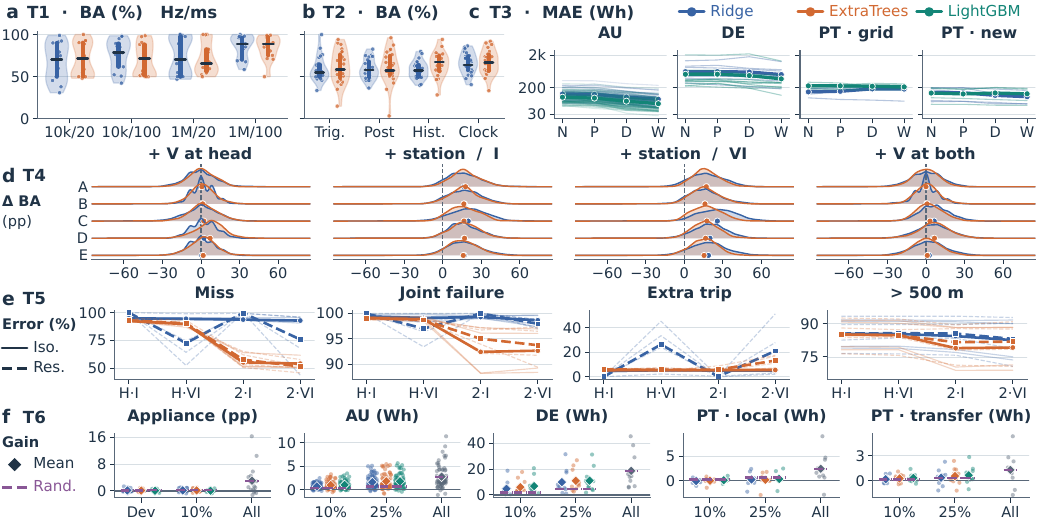}{ablation}{Observation value across six tasks. Device, household, and feeder comparisons show how sampling, history, weather, station placement, and selective requests affect accuracy, error and the number of additional readings required.}{Six panels show changes in balanced accuracy, consumption error, fault localization, inspection errors, and gains from selective readings at different request rates.}{!b}
\subsection{Benchmark Tasks}
PowerStateBench instantiates this paradigm in three power system applications and six evaluation tasks (Task~1--Task~6, abbreviated T1--T6).

\noindent\textbf{Electrical safety.} T1 identifies a loaded voltage drop from limited current measurements, testing whether models can distinguish states under similar current conditions.

\noindent\textbf{Household energy.} T2 distinguishes heating events of different appliances using aggregate power and time information. T3 recovers actual electricity consumption behind photovoltaic generation from net energy readings and auxiliary information. T6 decides whether to acquire additional observations and measures the realized benefit of that decision.

\noindent\textbf{Distribution networks.} T4 locates the ground-fault zone using electrical quantities from a limited set of stations and the network topology. Given the first ground contact, T5 decides whether to continue inspection and estimates the location of the second contact.

Together, the six tasks cover classification, regression, spatial localization, and active observation decisions. They test how well models distinguish physical states and use available observations.

\section{Experiments}
\label{sec:experiments}
We examine the challenges of state inference in real electrical settings, compare existing models, measure the value of additional observations across scenarios, and investigate when information from other tasks can replace physical measurements.

\subsection{Experimental Setup}
We evaluate 20 baselines, five each from classical machine learning (e.g., ExtraTrees~\cite{xt}), tabular deep learning, time series modeling (including linear adaptations~\cite{linear}), and graph neural networks. The first three families cover all six tasks. Graph models use nominal topology only in T4 and T5. Each task fixes inputs, splits, and scoring rules across models and five random seeds (42, 123, 2024, 2025, and 2026).

In Table~\ref{tab:psb-main}, PLE, TRes, LTS, TSM, SAGE, Jac, and Cheb denote PLEMLP, TabResNet, LightTS, TSMixer, GraphSAGE, JacobiConv, and ChebNetII, respectively. BA denotes balanced accuracy. PT-g and PT-n denote PTgrid and PTnew. A+B averages the two public feeders equally. In T5, Isol. and Res. denote isolated and resonant grounding. Extra is the same-site inspection rate. T6 reports household request rates, pooled savings and request counts. Gains are reductions in household appliance error (pp) or PV household MAE (Wh).

\subsection{State Inference Challenges in Real-World Electrical Scenarios}
\label{sec:challenges}

\noindent\textbf{Electrical observation characteristics.}
Figure~\ref{fig:field} shows how measured electrical variables differ in their distributions and dependence. In T4, median ground-fault currents are 5.33~A in the measurements and 5.40~A in the matched simulations. The agreement varies by signal. Median pre-fault positive-sequence currents are 10.17 and 42.24~A, respectively. Matching a single quantity captures one aspect of an event. Joint observations retain information about other physical differences.

\clearpage
\begin{table*}[p]
\centering
\caption{Results for 20 baselines over five seeds. Each cell shows the mean above its standard deviation. \textbf{Bold} and \underline{underlined} means rank first and second, respectively, before rounding.}
\label{tab:psb-main}
\begingroup
\definecolor{psInk}{HTML}{182E43}
\definecolor{psSoft}{HTML}{476277}
\definecolor{psRule}{HTML}{C8D5DF}
\definecolor{psEdge}{HTML}{94ACBD}
\definecolor{psBlue}{HTML}{133F6B}
\definecolor{psBlueBg}{HTML}{F0F6FC}
\definecolor{psOchre}{HTML}{704306}
\definecolor{psOchreBg}{HTML}{FFF8E4}
\definecolor{psViolet}{HTML}{39345F}
\definecolor{psVioletBg}{HTML}{F5F4FC}
\definecolor{psTeal}{HTML}{084C44}
\definecolor{psTealBg}{HTML}{F0FAF6}
\definecolor{psWin}{HTML}{004C3C}
\definecolor{psMint}{HTML}{EDF8F2}
\def\psz#1{\fontencoding{T1}\fontfamily{ptm}\fontseries{m}\fontshape{n}\fontsize{#1}{#1}\selectfont}
\def\psb#1{\psz{#1}\bfseries}
\def\psS{60pt}
\def\psRuleLine#1#2{\nointerlineskip{\color{#1}\hrule height#2pt}\nointerlineskip}
\def\psH#1#2{\vrule width0pt height#1pt depth#2pt\relax}
\def\psFill#1#2#3#4{\rlap{\color{#1}\vrule width#2 height#3pt depth#4pt}}
\def\psBand#1#2#3#4{\nointerlineskip\hbox to\linewidth{%
  \psFill{ps#1Bg}{\linewidth}{7.1}{2.65}\psH{7.1}{2.65}%
  \textcolor{ps#1}{\vrule width2pt height7.1pt depth2.65pt}\kern3.5pt
  {\psb{8.45}\color{ps#1}#2}\kern4pt{\psb{8.45}#3}\hfil
  {\psz{7.35}\color{ps#1}#4}\kern4pt}\nointerlineskip}
\def\psGrp#1#2{\hbox to\dimexpr\psW*5\relax{\hfil\vbox{\offinterlineskip
  \hbox to\dimexpr\psW*5-3pt\relax{\hfil\psH{6.7}{1.95}\psb{7.55}\color{ps#1}#2\hfil}%
  {\color{ps#1}\hrule height.55pt}}\hfil}}
\def\psCol#1{\hbox to\psW{\psH{7.0}{2.2}\hfil{\psb{7.25}#1}\hfil}}
\def\psHead#1#2{\edef\psW{\the\dimexpr(\linewidth-\psS)/#1\relax}%
  \psRuleLine{psInk}{.82}%
  \hbox to\linewidth{\hbox to\psS{\kern1.8pt\psb{7.3}\color{psSoft}Model family\hfil}%
  \psGrp{Blue}{Classical machine learning}\psGrp{Teal}{Tabular neural networks}\psGrp{Ochre}{Time series}%
  \ifnum#1=20\relax\psGrp{Violet}{Graph neural networks}\fi\hss}%
  \hbox to\linewidth{\hbox to\psS{\kern1.8pt\psb{7.4}Scope\hfil Metric\kern5.0pt}#2\hss}%
  \psRuleLine{psInk}{.55}}
\def\psLabel#1#2#3{\hbox to\psS{\kern1.7pt\hbox to19.35pt{\color{psSoft}\psz{7.05}#1\hfil}%
  {\psz{7.28}#2}\hfil{\color{psSoft}\fontsize{6.5}{6.5}\selectfont$#3$}\kern2pt}}
\def\psUL#1{\setbox0=\hbox{#1}\rlap{\raisebox{-.84pt}[0pt][0pt]{\rule{\wd0}{.30pt}}}\box0}
\def\psHalf{5.94}
\def\psValue#1#2#3#4{\hbox to\psW{%
  \ifnum#1=1\relax\psFill{psMint}{\psW}{\psHalf }{\psHalf }\fi
  \ifnum#4=1\relax\rlap{\color{psRule}\vrule width.35pt height\psHalf pt depth\psHalf pt}\fi
  \hfil\raisebox{-4.91pt}[\psHalf pt][\psHalf pt]{\vbox{\offinterlineskip
   \hbox to\psW{\psH{5.7}{0.0}\hfil\psz{7.7}%
    \ifcase#1\relax#2\or{\color{psWin}\bfseries#2}\or{\psUL{#2}}\fi\hfil}%
   \hbox to\psW{\psH{5.53}{0}\hfil{\color{psSoft}\psz{6.05}\textpm\kern.22pt#3}\hfil}}}\hfil}}
\def\psRow#1#2#3#4{\nointerlineskip\hbox to\linewidth{%
  \raisebox{-2.15pt}{\psLabel{#1}{#2}{#3}}#4\hss}\nointerlineskip}
\def\psBreak{\psRuleLine{psRule}{.30}}
\def\psEnd{\psRuleLine{psInk}{.82}}
\def\psGap{\psEnd\vskip1.35pt}
\color{psInk}\psz{7.4}\parindent=0pt\parskip=0pt
\par\noindent\vbox{\offinterlineskip
\psHead{15}{\psCol{RF}\psCol{ET}\psCol{XGB}\psCol{LGB}\psCol{Ridge}\psCol{MLP}\psCol{KAN}\psCol{PLE}\psCol{TabM}\psCol{TRes}\psCol{N-Lin}\psCol{TiDE}\psCol{D-Lin}\psCol{LTS}\psCol{TSM}}
\psBand{Blue}{T1}{Loaded voltage drop}{Proxy labels  /  device averages and pooled events  /  \%}
\psRow{Dev.}{BA}{\uparrow}{%
\psValue{0}{76.79}{0.34}{0}\psValue{0}{70.26}{1.96}{0}\psValue{0}{74.17}{2.18}{0}\psValue{0}{76.04}{0.53}{0}\psValue{0}{75.24}{0.00}{0}%
\psValue{0}{84.24}{2.74}{1}\psValue{0}{72.13}{3.17}{0}\psValue{1}{87.70}{2.20}{0}\psValue{0}{81.07}{2.78}{0}\psValue{2}{85.22}{2.86}{0}%
\psValue{0}{60.65}{4.58}{1}\psValue{0}{61.74}{3.86}{0}\psValue{0}{65.45}{3.92}{0}\psValue{0}{61.05}{3.02}{0}\psValue{0}{54.73}{3.69}{0}%
}
\psRow{}{Recall}{\uparrow}{%
\psValue{0}{75.50}{0.78}{0}\psValue{0}{72.13}{3.07}{0}\psValue{0}{82.81}{3.54}{0}\psValue{0}{83.11}{1.55}{0}\psValue{0}{62.45}{0.00}{0}%
\psValue{0}{85.40}{5.86}{1}\psValue{0}{75.04}{3.78}{0}\psValue{1}{93.12}{3.25}{0}\psValue{0}{79.02}{6.58}{0}\psValue{2}{86.39}{4.05}{0}%
\psValue{0}{70.39}{10.99}{1}\psValue{0}{71.84}{9.18}{0}\psValue{0}{73.33}{3.72}{0}\psValue{0}{65.54}{10.28}{0}\psValue{0}{52.93}{18.75}{0}%
}
\psRow{}{FPR}{\downarrow}{%
\psValue{0}{21.92}{0.44}{0}\psValue{0}{31.61}{6.29}{0}\psValue{0}{34.47}{2.78}{0}\psValue{0}{31.02}{1.36}{0}\psValue{1}{11.97}{0.00}{0}%
\psValue{0}{16.91}{3.82}{1}\psValue{0}{30.78}{8.00}{0}\psValue{0}{17.73}{2.10}{0}\psValue{0}{16.87}{4.27}{0}\psValue{2}{15.96}{3.77}{0}%
\psValue{0}{49.09}{10.71}{1}\psValue{0}{48.36}{8.40}{0}\psValue{0}{42.42}{5.51}{0}\psValue{0}{43.43}{10.48}{0}\psValue{0}{43.47}{16.15}{0}%
}
\psBreak
\psRow{Event}{F1}{\uparrow}{%
\psValue{0}{74.20}{0.12}{0}\psValue{0}{64.57}{2.18}{0}\psValue{0}{68.83}{2.13}{0}\psValue{0}{70.80}{0.51}{0}\psValue{0}{71.54}{0.00}{0}%
\psValue{2}{82.49}{3.35}{1}\psValue{0}{67.74}{3.67}{0}\psValue{1}{83.69}{2.51}{0}\psValue{0}{79.50}{2.81}{0}\psValue{0}{81.91}{3.43}{0}%
\psValue{0}{55.99}{4.88}{1}\psValue{0}{55.42}{3.65}{0}\psValue{0}{60.55}{3.33}{0}\psValue{0}{53.58}{2.90}{0}\psValue{0}{44.24}{9.50}{0}%
}
\psRow{}{AUPRC}{\uparrow}{%
\psValue{1}{87.06}{1.10}{0}\psValue{0}{77.74}{1.69}{0}\psValue{0}{80.70}{1.11}{0}\psValue{0}{80.31}{0.97}{0}\psValue{0}{78.53}{0.00}{0}%
\psValue{0}{79.48}{3.09}{1}\psValue{0}{65.52}{1.67}{0}\psValue{0}{74.60}{7.28}{0}\psValue{0}{76.47}{5.43}{0}\psValue{2}{85.91}{2.35}{0}%
\psValue{0}{50.90}{4.64}{1}\psValue{0}{46.56}{3.57}{0}\psValue{0}{62.67}{3.89}{0}\psValue{0}{47.52}{2.93}{0}\psValue{0}{41.63}{2.69}{0}%
}
\psRow{}{AUROC}{\uparrow}{%
\psValue{2}{92.34}{0.48}{0}\psValue{0}{86.80}{0.59}{0}\psValue{0}{89.57}{0.55}{0}\psValue{0}{90.04}{0.33}{0}\psValue{0}{87.82}{0.00}{0}%
\psValue{0}{91.11}{1.43}{1}\psValue{0}{81.07}{1.23}{0}\psValue{0}{90.61}{2.33}{0}\psValue{0}{88.85}{3.15}{0}\psValue{1}{92.49}{2.47}{0}%
\psValue{0}{65.94}{4.16}{1}\psValue{0}{64.13}{2.43}{0}\psValue{0}{75.62}{1.25}{0}\psValue{0}{64.89}{2.90}{0}\psValue{0}{58.30}{2.89}{0}%
}
\psBand{Blue}{T2}{Appliance identification}{Homes with both classes  /  washer vs. dishwasher  /  \%}
\psRow{Home}{BA}{\uparrow}{%
\psValue{0}{64.67}{0.21}{0}\psValue{1}{67.43}{0.61}{0}\psValue{0}{66.97}{0.65}{0}\psValue{2}{67.27}{0.84}{0}\psValue{0}{66.14}{0.00}{0}%
\psValue{0}{65.95}{1.19}{1}\psValue{0}{66.07}{0.30}{0}\psValue{0}{64.87}{1.11}{0}\psValue{0}{66.15}{1.33}{0}\psValue{0}{66.13}{1.63}{0}%
\psValue{0}{63.26}{1.68}{1}\psValue{0}{65.92}{0.75}{0}\psValue{0}{62.92}{0.57}{0}\psValue{0}{64.99}{1.02}{0}\psValue{0}{64.65}{0.55}{0}%
}
\psRow{Event}{Acc.}{\uparrow}{%
\psValue{0}{67.56}{0.27}{0}\psValue{0}{68.62}{0.22}{0}\psValue{2}{70.12}{0.69}{0}\psValue{1}{71.07}{0.31}{0}\psValue{0}{65.56}{0.00}{0}%
\psValue{0}{67.47}{0.90}{1}\psValue{0}{67.65}{0.20}{0}\psValue{0}{66.62}{1.38}{0}\psValue{0}{67.93}{1.31}{0}\psValue{0}{67.91}{0.93}{0}%
\psValue{0}{63.55}{1.02}{1}\psValue{0}{67.79}{1.01}{0}\psValue{0}{64.19}{0.89}{0}\psValue{0}{66.25}{0.87}{0}\psValue{0}{67.62}{0.83}{0}%
}
\psRow{}{Macro-F1}{\uparrow}{%
\psValue{0}{66.86}{0.35}{0}\psValue{0}{68.46}{0.38}{0}\psValue{2}{70.00}{0.84}{0}\psValue{1}{71.00}{0.32}{0}\psValue{0}{64.84}{0.00}{0}%
\psValue{0}{66.61}{1.77}{1}\psValue{0}{67.48}{0.33}{0}\psValue{0}{66.18}{1.84}{0}\psValue{0}{67.58}{1.84}{0}\psValue{0}{67.54}{0.73}{0}%
\psValue{0}{63.18}{0.71}{1}\psValue{0}{67.58}{0.98}{0}\psValue{0}{63.77}{0.65}{0}\psValue{0}{65.98}{0.82}{0}\psValue{0}{67.30}{0.99}{0}%
}
\psRow{}{AUPRC}{\uparrow}{%
\psValue{0}{76.85}{0.19}{0}\psValue{0}{78.15}{0.23}{0}\psValue{2}{81.54}{0.65}{0}\psValue{1}{81.73}{0.35}{0}\psValue{0}{71.19}{0.00}{0}%
\psValue{0}{77.45}{0.71}{1}\psValue{0}{75.69}{1.16}{0}\psValue{0}{77.75}{0.37}{0}\psValue{0}{77.70}{1.19}{0}\psValue{0}{78.54}{0.63}{0}%
\psValue{0}{70.45}{0.59}{1}\psValue{0}{78.37}{0.59}{0}\psValue{0}{69.87}{0.97}{0}\psValue{0}{76.30}{1.03}{0}\psValue{0}{77.58}{0.63}{0}%
}
\psRow{}{AUROC}{\uparrow}{%
\psValue{0}{74.91}{0.20}{0}\psValue{0}{76.32}{0.21}{0}\psValue{2}{79.13}{0.54}{0}\psValue{1}{79.66}{0.34}{0}\psValue{0}{70.71}{0.00}{0}%
\psValue{0}{75.79}{0.51}{1}\psValue{0}{74.88}{0.46}{0}\psValue{0}{75.76}{0.37}{0}\psValue{0}{76.00}{1.10}{0}\psValue{0}{76.02}{1.01}{0}%
\psValue{0}{70.52}{0.60}{1}\psValue{0}{76.17}{0.68}{0}\psValue{0}{69.89}{0.44}{0}\psValue{0}{73.86}{0.75}{0}\psValue{0}{75.38}{0.33}{0}%
}
\def\psHalf{6.50}
\psBand{Ochre}{T3}{Consumption masked by rooftop PV}{Household MAE and pooled RMSE  /  kWh}
\psRow{AU}{Score}{\downarrow}{%
\psValue{0}{0.10631}{0.00024}{0}\psValue{0}{0.12457}{0.00039}{0}\psValue{0}{0.09936}{0.00027}{0}\psValue{2}{0.09821}{0.00033}{0}\psValue{0}{0.11817}{0.00000}{0}%
\psValue{0}{0.10083}{0.00181}{1}\psValue{0}{0.11018}{0.00045}{0}\psValue{0}{0.10524}{0.00331}{0}\psValue{0}{0.10003}{0.00179}{0}\psValue{1}{0.09816}{0.00099}{0}%
\psValue{0}{0.11850}{0.00075}{1}\psValue{0}{0.09854}{0.00136}{0}\psValue{0}{0.11854}{0.00075}{0}\psValue{0}{0.11639}{0.00117}{0}\psValue{0}{0.11750}{0.00092}{0}%
}
\psRow{}{MAE}{\downarrow}{%
\psValue{0}{0.07059}{0.00007}{0}\psValue{0}{0.08609}{0.00031}{0}\psValue{2}{0.06505}{0.00010}{0}\psValue{1}{0.06423}{0.00012}{0}\psValue{0}{0.08792}{0.00000}{0}%
\psValue{0}{0.06914}{0.00184}{1}\psValue{0}{0.07454}{0.00045}{0}\psValue{0}{0.07193}{0.00304}{0}\psValue{0}{0.06810}{0.00122}{0}\psValue{0}{0.06663}{0.00075}{0}%
\psValue{0}{0.08866}{0.00035}{1}\psValue{0}{0.06643}{0.00091}{0}\psValue{0}{0.08825}{0.00061}{0}\psValue{0}{0.08630}{0.00098}{0}\psValue{0}{0.08714}{0.00098}{0}%
}
\psRow{}{RMSE}{\downarrow}{%
\psValue{0}{0.10245}{0.00009}{0}\psValue{0}{0.11986}{0.00039}{0}\psValue{0}{0.10158}{0.00040}{0}\psValue{0}{0.10010}{0.00021}{0}\psValue{0}{0.12318}{0.00000}{0}%
\psValue{0}{0.09942}{0.00249}{1}\psValue{0}{0.10715}{0.00047}{0}\psValue{0}{0.10392}{0.00288}{0}\psValue{0}{0.09878}{0.00297}{0}\psValue{2}{0.09759}{0.00132}{0}%
\psValue{0}{0.12345}{0.00082}{1}\psValue{1}{0.09682}{0.00121}{0}\psValue{0}{0.12259}{0.00096}{0}\psValue{0}{0.11957}{0.00154}{0}\psValue{0}{0.12117}{0.00189}{0}%
}
\psBreak
\psRow{DE}{MAE}{\downarrow}{%
\psValue{0}{0.46443}{0.00490}{0}\psValue{0}{0.51370}{0.00185}{0}\psValue{2}{0.39987}{0.00730}{0}\psValue{1}{0.37381}{0.00122}{0}\psValue{0}{0.50867}{0.00000}{0}%
\psValue{0}{0.47772}{0.01196}{1}\psValue{0}{0.50216}{0.00903}{0}\psValue{0}{0.47253}{0.00758}{0}\psValue{0}{0.45918}{0.00718}{0}\psValue{0}{0.52325}{0.00246}{0}%
\psValue{0}{0.50951}{0.00717}{1}\psValue{0}{0.48384}{0.02605}{0}\psValue{0}{0.52002}{0.00566}{0}\psValue{0}{0.52327}{0.01138}{0}\psValue{0}{0.51389}{0.00832}{0}%
}
\psRow{}{RMSE}{\downarrow}{%
\psValue{0}{0.77736}{0.01160}{0}\psValue{0}{0.82469}{0.00341}{0}\psValue{0}{0.75179}{0.01606}{0}\psValue{1}{0.69032}{0.00312}{0}\psValue{0}{0.75216}{0.00000}{0}%
\psValue{0}{0.79841}{0.02339}{1}\psValue{0}{0.75549}{0.01405}{0}\psValue{0}{0.81826}{0.02589}{0}\psValue{2}{0.74686}{0.02182}{0}\psValue{0}{0.86691}{0.01158}{0}%
\psValue{0}{0.75928}{0.00576}{1}\psValue{0}{0.75775}{0.03476}{0}\psValue{0}{0.76314}{0.01173}{0}\psValue{0}{0.78421}{0.01928}{0}\psValue{0}{0.77837}{0.01799}{0}%
}
\psBreak
\psRow{PT-g}{MAE}{\downarrow}{%
\psValue{0}{0.19149}{0.00075}{0}\psValue{0}{0.20189}{0.00130}{0}\psValue{0}{0.21206}{0.00545}{0}\psValue{0}{0.21141}{0.00447}{0}\psValue{0}{0.18123}{0.00000}{0}%
\psValue{0}{0.19659}{0.01257}{1}\psValue{0}{0.20956}{0.00996}{0}\psValue{0}{0.18949}{0.01054}{0}\psValue{0}{0.19157}{0.00560}{0}\psValue{0}{0.19781}{0.02124}{0}%
\psValue{0}{0.19058}{0.02432}{1}\psValue{0}{0.19032}{0.01489}{0}\psValue{2}{0.18022}{0.01097}{0}\psValue{0}{0.19213}{0.01163}{0}\psValue{1}{0.17476}{0.00612}{0}%
}
\psRow{}{RMSE}{\downarrow}{%
\psValue{0}{0.25684}{0.00238}{0}\psValue{0}{0.26155}{0.00144}{0}\psValue{0}{0.27274}{0.00688}{0}\psValue{0}{0.27393}{0.00629}{0}\psValue{0}{0.24558}{0.00000}{0}%
\psValue{0}{0.25758}{0.01544}{1}\psValue{0}{0.27436}{0.01314}{0}\psValue{1}{0.23700}{0.01094}{0}\psValue{0}{0.24398}{0.00687}{0}\psValue{0}{0.27062}{0.02103}{0}%
\psValue{0}{0.25945}{0.03096}{1}\psValue{0}{0.24344}{0.02304}{0}\psValue{0}{0.24823}{0.01365}{0}\psValue{0}{0.25530}{0.01318}{0}\psValue{2}{0.23737}{0.00894}{0}%
}
\psBreak
\psRow{PT-n}{MAE}{\downarrow}{%
\psValue{1}{0.09926}{0.00129}{0}\psValue{0}{0.11188}{0.00311}{0}\psValue{0}{0.13457}{0.00817}{0}\psValue{0}{0.12960}{0.00750}{0}\psValue{2}{0.10512}{0.00000}{0}%
\psValue{0}{0.11870}{0.01872}{1}\psValue{0}{0.12449}{0.01394}{0}\psValue{0}{0.13188}{0.01106}{0}\psValue{0}{0.11834}{0.00847}{0}\psValue{0}{0.11636}{0.01134}{0}%
\psValue{0}{0.11058}{0.00714}{1}\psValue{0}{0.14394}{0.02001}{0}\psValue{0}{0.10910}{0.00993}{0}\psValue{0}{0.12088}{0.01855}{0}\psValue{0}{0.12223}{0.00661}{0}%
}
\psRow{}{RMSE}{\downarrow}{%
\psValue{1}{0.12533}{0.00232}{0}\psValue{0}{0.14316}{0.00521}{0}\psValue{0}{0.19876}{0.01445}{0}\psValue{0}{0.20120}{0.01413}{0}\psValue{2}{0.13347}{0.00000}{0}%
\psValue{0}{0.15330}{0.02454}{1}\psValue{0}{0.15856}{0.01703}{0}\psValue{0}{0.17022}{0.01408}{0}\psValue{0}{0.15128}{0.00972}{0}\psValue{0}{0.15224}{0.01445}{0}%
\psValue{0}{0.14197}{0.01004}{1}\psValue{0}{0.18613}{0.02447}{0}\psValue{0}{0.13898}{0.01277}{0}\psValue{0}{0.15024}{0.02140}{0}\psValue{0}{0.15468}{0.01030}{0}%
}
\def\psHalf{5.94}
\psBand{Teal}{T6}{Value of extra readings}{Australian PV  /  27,690 requests  /  10.00\% requested, 90.00\% saved}
\psRow{App.}{Gain, pp}{\uparrow}{%
\psValue{0}{0.40}{0.01}{0}\psValue{0}{0.12}{0.05}{0}\psValue{2}{0.43}{0.09}{0}\psValue{0}{0.08}{0.05}{0}\psValue{0}{0.16}{0.00}{0}%
\psValue{0}{0.26}{0.43}{1}\psValue{0}{0.21}{0.17}{0}\psValue{0}{0.15}{0.21}{0}\psValue{1}{0.89}{0.44}{0}\psValue{0}{0.28}{0.36}{0}%
\psValue{0}{0.15}{0.13}{1}\psValue{0}{0.42}{0.60}{0}\psValue{0}{0.13}{0.07}{0}\psValue{0}{0.19}{0.12}{0}\psValue{0}{0.29}{0.34}{0}%
}
\psRow{}{Ask, \%}{\downarrow}{%
\psValue{0}{10.90}{0.53}{0}\psValue{2}{5.54}{0.28}{0}\psValue{0}{11.35}{0.99}{0}\psValue{0}{9.06}{0.85}{0}\psValue{0}{8.30}{0.00}{0}%
\psValue{0}{6.72}{8.37}{1}\psValue{0}{8.42}{5.96}{0}\psValue{1}{4.16}{3.87}{0}\psValue{0}{17.30}{8.74}{0}\psValue{0}{11.77}{5.57}{0}%
\psValue{0}{7.75}{4.18}{1}\psValue{0}{14.28}{18.85}{0}\psValue{0}{6.14}{1.78}{0}\psValue{0}{7.36}{3.38}{0}\psValue{0}{12.20}{12.97}{0}%
}
\psRow{}{Save, \%}{\uparrow}{%
\psValue{0}{91.43}{0.41}{0}\psValue{0}{94.54}{0.31}{0}\psValue{0}{90.99}{0.63}{0}\psValue{0}{91.38}{0.72}{0}\psValue{0}{90.75}{0.00}{0}%
\psValue{2}{94.75}{5.34}{1}\psValue{0}{90.59}{6.59}{0}\psValue{1}{97.33}{2.50}{0}\psValue{0}{85.37}{7.47}{0}\psValue{0}{89.64}{4.58}{0}%
\psValue{0}{92.22}{4.24}{1}\psValue{0}{85.36}{17.74}{0}\psValue{0}{93.62}{1.88}{0}\psValue{0}{92.21}{3.08}{0}\psValue{0}{88.20}{12.26}{0}%
}
\psRow{}{Requests}{\downarrow}{%
\psValue{0}{533.8}{25.7}{0}\psValue{0}{340.2}{19.1}{0}\psValue{0}{561.6}{39.4}{0}\psValue{0}{537.0}{45.1}{0}\psValue{0}{576.0}{0.0}{0}%
\psValue{2}{327.0}{332.7}{1}\psValue{0}{586.2}{410.4}{0}\psValue{1}{166.2}{156.0}{0}\psValue{0}{911.4}{465.1}{0}\psValue{0}{645.6}{285.5}{0}%
\psValue{0}{484.8}{263.9}{1}\psValue{0}{912.0}{1105.0}{0}\psValue{0}{397.6}{117.3}{0}\psValue{0}{485.6}{191.6}{0}\psValue{0}{735.0}{764.1}{0}%
}
\psBreak
\psRow{AU}{Gain, Wh}{\uparrow}{%
\psValue{0}{1.018}{0.015}{0}\psValue{0}{0.964}{0.016}{0}\psValue{0}{0.942}{0.026}{0}\psValue{0}{1.001}{0.013}{0}\psValue{0}{0.671}{0.000}{0}%
\psValue{0}{0.951}{0.020}{1}\psValue{0}{0.875}{0.014}{0}\psValue{1}{1.027}{0.007}{0}\psValue{2}{1.026}{0.013}{0}\psValue{0}{0.942}{0.018}{0}%
\psValue{0}{0.672}{0.008}{1}\psValue{0}{0.928}{0.025}{0}\psValue{0}{0.665}{0.006}{0}\psValue{0}{0.822}{0.020}{0}\psValue{0}{0.792}{0.020}{0}%
}
\psGap
\psHead{20}{\psCol{RF}\psCol{ET}\psCol{XGB}\psCol{LGB}\psCol{Ridge}\psCol{MLP}\psCol{KAN}\psCol{PLE}\psCol{TabM}\psCol{TRes}\psCol{N-Lin}\psCol{TiDE}\psCol{D-Lin}\psCol{LTS}\psCol{TSM}\psCol{GCN}\psCol{SAGE}\psCol{Jac}\psCol{Cheb}\psCol{SIGN}}
\psBand{Violet}{T4}{Fault zone localization}{Public A and B  /  local C and D  /  reconstructed E  /  \%}
\psRow{A+B}{Acc.}{\uparrow}{%
\psValue{0}{36.44}{0.28}{0}\psValue{0}{33.66}{0.15}{0}\psValue{1}{37.45}{0.19}{0}\psValue{2}{37.21}{0.29}{0}\psValue{0}{33.47}{0.00}{0}%
\psValue{0}{33.37}{0.08}{1}\psValue{0}{33.38}{0.38}{0}\psValue{0}{33.24}{0.48}{0}\psValue{0}{32.90}{0.15}{0}\psValue{0}{33.35}{0.33}{0}%
\psValue{0}{33.13}{0.43}{1}\psValue{0}{33.40}{0.20}{0}\psValue{0}{33.26}{0.47}{0}\psValue{0}{33.14}{0.35}{0}\psValue{0}{33.37}{0.30}{0}%
\psValue{0}{33.59}{0.45}{1}\psValue{0}{33.48}{0.31}{0}\psValue{0}{33.31}{0.49}{0}\psValue{0}{33.42}{0.30}{0}\psValue{0}{33.51}{0.43}{0}%
}
\psRow{}{Macro-F1}{\uparrow}{%
\psValue{0}{36.37}{0.27}{0}\psValue{0}{33.65}{0.15}{0}\psValue{1}{36.89}{0.17}{0}\psValue{2}{36.88}{0.26}{0}\psValue{0}{33.39}{0.00}{0}%
\psValue{0}{26.80}{2.71}{1}\psValue{0}{31.44}{1.32}{0}\psValue{0}{26.07}{2.40}{0}\psValue{0}{26.33}{3.38}{0}\psValue{0}{28.34}{0.97}{0}%
\psValue{0}{32.12}{0.62}{1}\psValue{0}{29.79}{1.49}{0}\psValue{0}{32.28}{0.25}{0}\psValue{0}{31.30}{0.89}{0}\psValue{0}{31.16}{1.12}{0}%
\psValue{0}{24.86}{1.82}{1}\psValue{0}{24.60}{2.91}{0}\psValue{0}{28.06}{2.86}{0}\psValue{0}{27.55}{1.92}{0}\psValue{0}{27.31}{1.87}{0}%
}
\psBreak
\psRow{A}{Acc.}{\uparrow}{%
\psValue{0}{36.63}{0.39}{0}\psValue{0}{33.85}{0.30}{0}\psValue{2}{37.40}{0.38}{0}\psValue{1}{37.42}{0.23}{0}\psValue{0}{33.88}{0.00}{0}%
\psValue{0}{33.82}{0.47}{1}\psValue{0}{33.43}{0.56}{0}\psValue{0}{33.52}{0.66}{0}\psValue{0}{33.03}{0.43}{0}\psValue{0}{33.56}{0.57}{0}%
\psValue{0}{33.81}{0.36}{1}\psValue{0}{33.58}{0.32}{0}\psValue{0}{33.40}{0.53}{0}\psValue{0}{33.28}{0.43}{0}\psValue{0}{33.67}{0.48}{0}%
\psValue{0}{33.88}{0.47}{1}\psValue{0}{33.88}{0.48}{0}\psValue{0}{33.52}{0.94}{0}\psValue{0}{33.35}{0.50}{0}\psValue{0}{33.45}{0.47}{0}%
}
\psRow{B}{Acc.}{\uparrow}{%
\psValue{0}{36.25}{0.28}{0}\psValue{0}{33.48}{0.28}{0}\psValue{1}{37.49}{0.40}{0}\psValue{2}{36.99}{0.59}{0}\psValue{0}{33.06}{0.00}{0}%
\psValue{0}{32.92}{0.44}{1}\psValue{0}{33.32}{0.71}{0}\psValue{0}{32.95}{0.56}{0}\psValue{0}{32.78}{0.22}{0}\psValue{0}{33.14}{0.14}{0}%
\psValue{0}{32.45}{0.55}{1}\psValue{0}{33.23}{0.42}{0}\psValue{0}{33.13}{0.76}{0}\psValue{0}{33.01}{0.40}{0}\psValue{0}{33.07}{0.41}{0}%
\psValue{0}{33.30}{0.50}{1}\psValue{0}{33.07}{0.29}{0}\psValue{0}{33.10}{0.12}{0}\psValue{0}{33.50}{0.35}{0}\psValue{0}{33.56}{0.49}{0}%
}
\psBreak
\psRow{C}{Acc.}{\uparrow}{%
\psValue{0}{45.09}{0.28}{0}\psValue{0}{40.44}{0.32}{0}\psValue{1}{46.16}{0.58}{0}\psValue{2}{46.13}{0.20}{0}\psValue{0}{44.27}{0.00}{0}%
\psValue{0}{38.83}{1.02}{1}\psValue{0}{36.85}{0.49}{0}\psValue{0}{37.10}{2.15}{0}\psValue{0}{39.99}{0.33}{0}\psValue{0}{38.97}{0.80}{0}%
\psValue{0}{36.20}{2.26}{1}\psValue{0}{39.20}{0.66}{0}\psValue{0}{35.66}{1.14}{0}\psValue{0}{44.07}{1.74}{0}\psValue{0}{34.58}{0.86}{0}%
\psValue{0}{38.76}{2.24}{1}\psValue{0}{39.01}{2.41}{0}\psValue{0}{40.88}{0.58}{0}\psValue{0}{40.19}{1.13}{0}\psValue{0}{38.87}{2.99}{0}%
}
\psRow{D}{Acc.}{\uparrow}{%
\psValue{0}{47.09}{0.09}{0}\psValue{0}{44.28}{0.34}{0}\psValue{2}{48.10}{0.48}{0}\psValue{1}{48.90}{0.28}{0}\psValue{0}{40.27}{0.00}{0}%
\psValue{0}{42.62}{0.46}{1}\psValue{0}{38.75}{0.51}{0}\psValue{0}{41.56}{1.34}{0}\psValue{0}{42.62}{4.83}{0}\psValue{0}{41.85}{0.74}{0}%
\psValue{0}{33.76}{0.31}{1}\psValue{0}{44.10}{1.09}{0}\psValue{0}{33.73}{0.32}{0}\psValue{0}{36.99}{4.42}{0}\psValue{0}{33.91}{0.65}{0}%
\psValue{0}{38.68}{5.76}{1}\psValue{0}{44.02}{0.70}{0}\psValue{0}{42.61}{4.62}{0}\psValue{0}{42.52}{5.32}{0}\psValue{0}{44.25}{0.32}{0}%
}
\psBreak
\psRow{E}{Acc.}{\uparrow}{%
\psValue{0}{38.81}{0.37}{0}\psValue{0}{34.51}{0.33}{0}\psValue{1}{40.40}{0.35}{0}\psValue{2}{40.07}{0.38}{0}\psValue{0}{36.27}{0.00}{0}%
\psValue{0}{33.65}{0.70}{1}\psValue{0}{33.71}{0.28}{0}\psValue{0}{33.00}{0.49}{0}\psValue{0}{33.59}{0.22}{0}\psValue{0}{33.42}{0.58}{0}%
\psValue{0}{32.91}{0.49}{1}\psValue{0}{33.70}{0.52}{0}\psValue{0}{33.02}{0.77}{0}\psValue{0}{33.35}{0.65}{0}\psValue{0}{33.40}{0.36}{0}%
\psValue{0}{33.52}{0.25}{1}\psValue{0}{33.61}{0.47}{0}\psValue{0}{33.65}{0.63}{0}\psValue{0}{33.42}{0.12}{0}\psValue{0}{33.82}{0.48}{0}%
}
\psBand{Violet}{T5}{Second-fault inspection}{Equal weights for feeders A, B, E and F  /  \%}
\psRow{Isol.}{Failure}{\downarrow}{%
\psValue{0}{86.06}{0.14}{0}\psValue{0}{92.63}{0.08}{0}\psValue{1}{83.97}{0.16}{0}\psValue{2}{84.20}{0.09}{0}\psValue{0}{98.65}{0.00}{0}%
\psValue{0}{88.85}{0.46}{1}\psValue{0}{98.69}{0.14}{0}\psValue{0}{92.41}{3.34}{0}\psValue{0}{86.97}{0.27}{0}\psValue{0}{89.26}{0.28}{0}%
\psValue{0}{99.02}{0.08}{1}\psValue{0}{87.86}{0.42}{0}\psValue{0}{99.09}{0.10}{0}\psValue{0}{99.03}{0.19}{0}\psValue{0}{94.84}{0.46}{0}%
\psValue{0}{87.41}{0.27}{1}\psValue{0}{87.51}{0.22}{0}\psValue{0}{88.81}{1.02}{0}\psValue{0}{87.87}{0.95}{0}\psValue{0}{88.80}{0.85}{0}%
}
\psRow{}{Miss}{\downarrow}{%
\psValue{0}{50.58}{0.27}{0}\psValue{0}{54.05}{0.24}{0}\psValue{1}{49.28}{0.20}{0}\psValue{2}{49.42}{0.06}{0}\psValue{0}{92.85}{0.00}{0}%
\psValue{0}{55.62}{0.54}{1}\psValue{0}{94.18}{0.26}{0}\psValue{0}{70.08}{10.54}{0}\psValue{0}{51.73}{0.22}{0}\psValue{0}{56.62}{0.36}{0}%
\psValue{0}{95.00}{0.21}{1}\psValue{0}{54.92}{0.61}{0}\psValue{0}{94.85}{0.28}{0}\psValue{0}{94.92}{0.35}{0}\psValue{0}{64.96}{2.48}{0}%
\psValue{0}{52.64}{0.51}{1}\psValue{0}{53.22}{0.47}{0}\psValue{0}{53.70}{1.19}{0}\psValue{0}{53.17}{0.78}{0}\psValue{0}{53.56}{0.37}{0}%
}
\psRow{}{Extra}{\downarrow}{%
\psValue{0}{5.30}{0.19}{0}\psValue{0}{5.45}{0.19}{0}\psValue{0}{5.44}{0.17}{0}\psValue{0}{5.62}{0.16}{0}\psValue{0}{4.88}{0.00}{0}%
\psValue{0}{4.85}{0.30}{1}\psValue{0}{5.22}{0.18}{0}\psValue{1}{4.26}{0.48}{0}\psValue{0}{5.22}{0.29}{0}\psValue{0}{5.15}{0.51}{0}%
\psValue{0}{4.86}{0.28}{1}\psValue{0}{5.13}{0.33}{0}\psValue{0}{5.36}{0.44}{0}\psValue{0}{5.19}{0.31}{0}\psValue{2}{4.67}{0.38}{0}%
\psValue{0}{4.87}{0.24}{1}\psValue{0}{5.10}{0.50}{0}\psValue{0}{4.97}{0.34}{0}\psValue{0}{5.16}{0.31}{0}\psValue{0}{5.02}{0.08}{0}%
}
\psRow{}{F1}{\uparrow}{%
\psValue{0}{63.70}{0.20}{0}\psValue{0}{60.57}{0.15}{0}\psValue{1}{64.75}{0.19}{0}\psValue{2}{64.57}{0.08}{0}\psValue{0}{12.71}{0.00}{0}%
\psValue{0}{59.19}{0.56}{1}\psValue{0}{10.47}{0.45}{0}\psValue{0}{41.72}{12.98}{0}\psValue{0}{62.65}{0.24}{0}\psValue{0}{58.15}{0.41}{0}%
\psValue{0}{9.09}{0.36}{1}\psValue{0}{59.78}{0.45}{0}\psValue{0}{9.30}{0.49}{0}\psValue{0}{9.20}{0.59}{0}\psValue{0}{49.96}{2.50}{0}%
\psValue{0}{62.08}{0.40}{1}\psValue{0}{61.46}{0.41}{0}\psValue{0}{61.02}{1.15}{0}\psValue{0}{61.39}{0.61}{0}\psValue{0}{61.18}{0.40}{0}%
}
\psBreak
\psRow{Res.}{Failure}{\downarrow}{%
\psValue{0}{86.42}{0.32}{0}\psValue{0}{93.72}{0.22}{0}\psValue{1}{83.87}{0.39}{0}\psValue{2}{84.55}{0.31}{0}\psValue{0}{97.95}{0.00}{0}%
\psValue{0}{89.31}{0.45}{1}\psValue{0}{98.98}{0.37}{0}\psValue{0}{92.46}{2.35}{0}\psValue{0}{87.02}{0.78}{0}\psValue{0}{89.14}{0.29}{0}%
\psValue{0}{97.19}{2.90}{1}\psValue{0}{89.77}{0.46}{0}\psValue{0}{97.53}{2.13}{0}\psValue{0}{96.93}{3.31}{0}\psValue{0}{95.38}{1.19}{0}%
\psValue{0}{88.08}{0.82}{1}\psValue{0}{88.37}{0.75}{0}\psValue{0}{91.80}{1.59}{0}\psValue{0}{92.95}{1.09}{0}\psValue{0}{91.10}{0.67}{0}%
}
\psRow{}{Miss}{\downarrow}{%
\psValue{0}{45.19}{0.63}{0}\psValue{0}{51.43}{0.52}{0}\psValue{1}{42.86}{0.55}{0}\psValue{2}{42.92}{0.68}{0}\psValue{0}{75.80}{0.00}{0}%
\psValue{0}{53.68}{0.79}{1}\psValue{0}{93.21}{2.96}{0}\psValue{0}{65.38}{8.74}{0}\psValue{0}{43.45}{2.01}{0}\psValue{0}{50.14}{2.81}{0}%
\psValue{0}{80.45}{21.12}{1}\psValue{0}{46.23}{2.79}{0}\psValue{0}{82.44}{11.91}{0}\psValue{0}{79.57}{21.64}{0}\psValue{0}{58.96}{5.32}{0}%
\psValue{0}{47.27}{2.36}{1}\psValue{0}{48.60}{1.55}{0}\psValue{0}{64.56}{6.02}{0}\psValue{0}{69.69}{5.46}{0}\psValue{0}{59.09}{1.67}{0}%
}
\psRow{}{Extra}{\downarrow}{%
\psValue{0}{12.19}{0.50}{0}\psValue{0}{13.14}{0.37}{0}\psValue{0}{14.09}{0.75}{0}\psValue{0}{16.13}{1.30}{0}\psValue{0}{21.00}{0.00}{0}%
\psValue{0}{11.63}{1.16}{1}\psValue{1}{6.22}{2.28}{0}\psValue{0}{12.65}{1.80}{0}\psValue{0}{18.04}{3.49}{0}\psValue{0}{17.31}{4.11}{0}%
\psValue{0}{18.61}{19.89}{1}\psValue{0}{22.56}{3.56}{0}\psValue{0}{17.77}{11.47}{0}\psValue{0}{20.78}{21.24}{0}\psValue{0}{11.10}{5.68}{0}%
\psValue{0}{18.99}{3.27}{1}\psValue{0}{17.43}{1.84}{0}\psValue{0}{7.37}{3.10}{0}\psValue{2}{6.94}{2.41}{0}\psValue{0}{9.72}{1.23}{0}%
}
\psRow{}{F1}{\uparrow}{%
\psValue{0}{65.45}{0.34}{0}\psValue{0}{59.99}{0.38}{0}\psValue{1}{66.53}{0.23}{0}\psValue{2}{65.85}{0.14}{0}\psValue{0}{27.49}{0.00}{0}%
\psValue{0}{58.45}{0.54}{1}\psValue{0}{11.53}{4.36}{0}\psValue{0}{44.66}{10.07}{0}\psValue{0}{64.63}{0.47}{0}\psValue{0}{59.51}{1.00}{0}%
\psValue{0}{23.84}{17.54}{1}\psValue{0}{60.88}{1.02}{0}\psValue{0}{23.06}{12.24}{0}\psValue{0}{23.86}{20.44}{0}\psValue{0}{53.39}{3.05}{0}%
\psValue{0}{61.22}{0.80}{1}\psValue{0}{60.81}{0.89}{0}\psValue{0}{48.64}{5.71}{0}\psValue{0}{43.58}{5.52}{0}\psValue{0}{53.38}{1.35}{0}%
}
\psEnd
}\par\endgroup
\end{table*}

\clearpage
\raggedbottom
\resultfigure{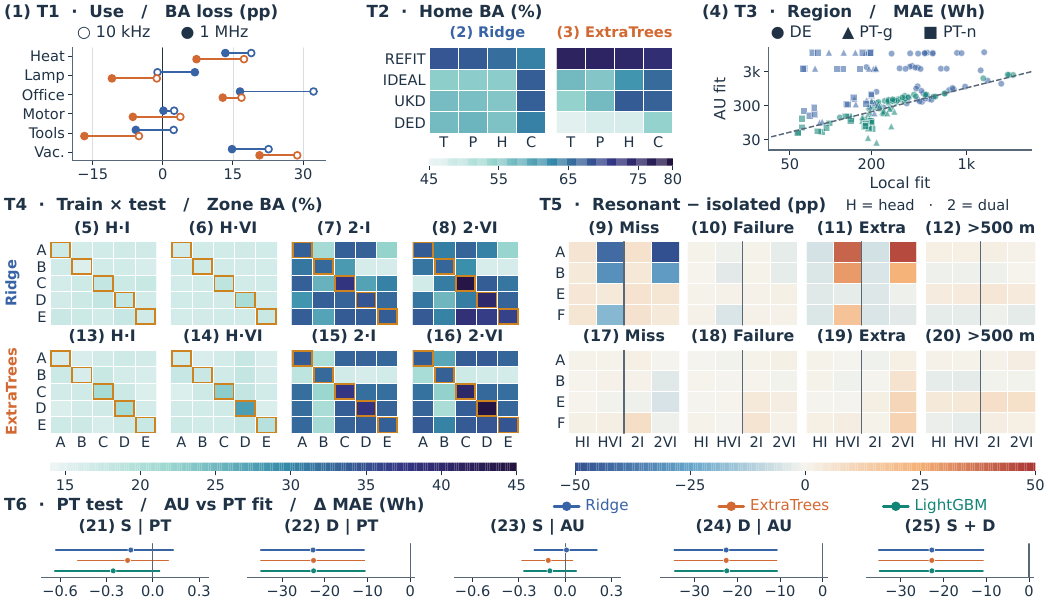}{transfer}{Generalization across appliance uses, homes, regions, feeders, and grounding modes. The transfer matrices separate changes in training data from changes in observations, including the addition of a second station on an unseen feeder.}{Grouped plots compare household and regional errors, five-by-five zone transfer matrices, inspection shifts, and paired effects of transferring the selector or downstream model.}{!t}
\noindent\textbf{Impact of operating conditions on state inference.}
Figure~\ref{fig:sweeps} compares operating conditions on six feeders. In T4 and T5, voltage and current changes and inference errors vary with fault resistance and neutral grounding. Applying a load step to the same fault events changes predictive performance even though fault locations remain fixed. In the highest T4 resistance bin, for example, mean zone error rises from 27.74\% to 34.13\%.

The central challenge is to distinguish differences in physical state from changes in observations induced by operating conditions. Even when the target state remains fixed, changes in operating conditions can substantially alter a model's predictions.

\subsection{Benchmark Model Performance}

Table~\ref{tab:psb-main} compares 20 models across six tasks. Performance varies by task. Two network results illustrate the difficulty of inference from limited observations.

In T4, the highest accuracy across the two public feeders A and B is just 37.45\%, with equal weight per feeder. In T5 under simulated isolated-neutral operation, even the best baseline has an 83.97\% joint failure rate at distinct sites. A failure occurs when the model stops prematurely or its location estimate misses the second contact by more than 500~m, counting overlapping failures once. XGBoost~\cite{xgb} achieves both best results.

\resultfigure{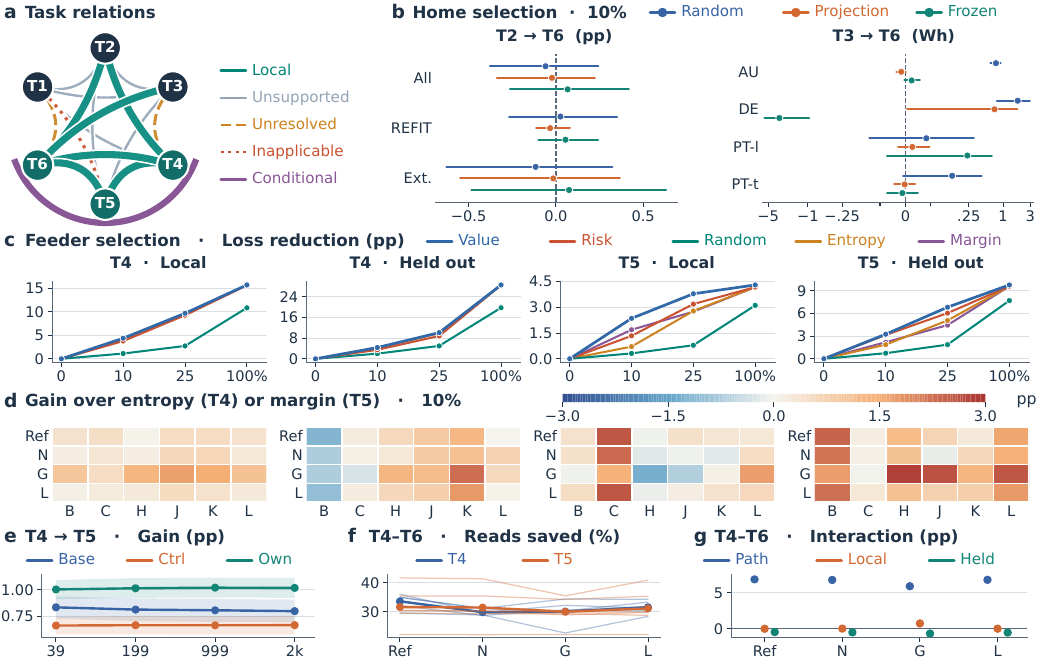}{relations}{Task relations and selective observation. Six pairs have local support. Branch readings can be omitted when all feasible outcomes imply the same prediction, preserving the complete two-read prediction under nominal simulated conditions.}{A network of fifteen hypotheses is paired with residential contrasts, branch selection gains, transfer controls, avoided reads and interaction intervals.}{!t}
In T1, PLEMLP reaches 93.12\% recall with a 17.73\% false alarm rate. In T2, the best household-level balanced accuracy is 67.43\%. Performance varies across homes. In a separate matched analysis, residual network errors rise from 22.8\% on ordinary dishwasher events to 62.0\% on difficult events. In T3, a temporal convolutional model incurs about 2.5 times its overall mean absolute error on difficult intervals in unseen Australian homes (0.154 versus 0.061~kWh). Photovoltaic generation can mask substantial differences in consumption. Increasing model complexity alone does not resolve state ambiguity in these tasks. This challenge across model families points to a new research direction in the joint design of observation and inference methods.

\subsection{Observation Value and Cross-Scenario Generalization}

\noindent\textbf{Value of additional observations.}
Figure~\ref{fig:ablation} compares observation configurations across all six tasks, varying current sampling rates and time windows, household consumption history, weather information, and measurement locations. In T4, adding a second station increases fault zone accuracy by 15.30 to 25.63 percentage points when both stations measure voltage and current. T6 quantifies the benefit of selective acquisition by measuring error reductions at different request rates. In appliance attribution, waiting on every eligible event improves accuracy by 3.07 points, but selective requests do not consistently outperform random requests at the same rate. Improving inference thus also requires choosing which observations to acquire.

\noindent\textbf{Cross-scenario generalization.}
Figure~\ref{fig:transfer} examines transfer to unseen appliance uses, households, regions, feeders, and grounding conditions. The second station improves accuracy in 37 of 40 cross-feeder comparisons. The value of an additional observation depends on both what is measured and when it is acquired.

\subsection{How Can Cross-Task Information Replace Additional Observations?}
Figure~\ref{fig:relations} examines whether information from the six tasks can be reused across tasks. Six of the 15 pairwise hypotheses receive local empirical support. Four of the five other tasks are linked to T6, connecting acquisition decisions to several forms of electrical state inference.

\flushbottom
Under specific conditions, existing inference results can replace some additional physical observations. T4 and T5 have different targets, yet both can use available information to guide subsequent readings. If every feasible outcome of the second branch reading yields the same complete prediction, the first reading suffices. Relative to always reading both branches, selective acquisition saves 33.54\% of all T4 readings and 31.57\% of all T5 readings while reproducing every nominal two-read prediction (Figure~\ref{fig:relations}f). In a separate historical validation on four additional feeders, the corresponding reductions in \emph{second} readings are 53.54\% and 28.08\%.

The shared decision rule saves branch readings while preserving the full two-read prediction under nominal conditions. The savings depend on which second reports remain feasible. These findings extend observation selection to information already available from other tasks and motivate joint design of state inference models and acquisition policies.

\section{Conclusion}
PowerStateBench brings together benchmark datasets, construction tools, and a Python library for power system state inference under limited observations. Its bidirectional controlled construction separates changes in physical state from changes in the information available to a model. Across three scenarios, strong models still confuse distinct states that yield similar measurements. Additional observations can improve inference substantially, with gains that depend on the measurement and operating conditions. Information from related tasks can sometimes replace further physical readings while preserving the prediction obtained with all readings. These findings broaden the research objective beyond predictive accuracy alone and motivate joint optimization of inference models, electrical observations, and information sharing across tasks.

\clearpage
\balance
\bibliographystyle{ACM-Reference-Format}
\bibliography{references}
\end{document}